\documentclass[10pt,twocolumn,letterpaper]{article}

\ifdefined\pdfminorversion
\fi

\usepackage[pagenumbers]{cvpr} 

\usepackage{microtype}
\usepackage{cuted}

\usepackage{colortbl,tabularx,pifont,bm}
\definecolor{oursrow}{HTML}{E3EEF9} 
\newcolumntype{Y}{>{\centering\arraybackslash}X}

\newcommand{\ours}{MontageDiT}
\newcommand{\data}{MotionMontage}
\newcommand{\hy}{HY-Motion}
\newcommand{\x}{\mathbf{x}}
\newcommand{\veps}{\bm{\epsilon}}

\definecolor{cvprblue}{rgb}{0.21,0.49,0.74}
\usepackage[pagebackref,breaklinks,colorlinks,allcolors=cvprblue]{hyperref}

\def\confName{CVPR}
\def\confYear{2027}

\title{MotionMontage: Towards Controllable Cinematic \\ Human–Camera Motion Generation}

\author{
    Ruizhang Xu\textsuperscript{1,*} \quad
    Yunqi Zhao\textsuperscript{1,2,*} \quad
    Zhongyuan Hu\textsuperscript{1,*} \quad
    Jun Dong\textsuperscript{1} \quad
    Jiazhi Shu\textsuperscript{3} \quad
    Lijie Guo\textsuperscript{1} \\
    Ronghui Li\textsuperscript{1} \quad
    Jie Guo\textsuperscript{2} \quad
    Di Kang\textsuperscript{4} \quad
    Linchao Bao\textsuperscript{4} \quad
    Xiu Li\textsuperscript{1} \\[4pt]
    \textsuperscript{1}Tsinghua University \quad
    \textsuperscript{2}Peng Cheng Laboratory \\
    \textsuperscript{3}The Hong Kong University of Science and Technology \quad
    \textsuperscript{4}Tencent \\[2pt]
}

\begin{document}

\maketitle

\begin{strip}
    \centering
    \vspace{-2cm}
    \includegraphics[width=\linewidth]{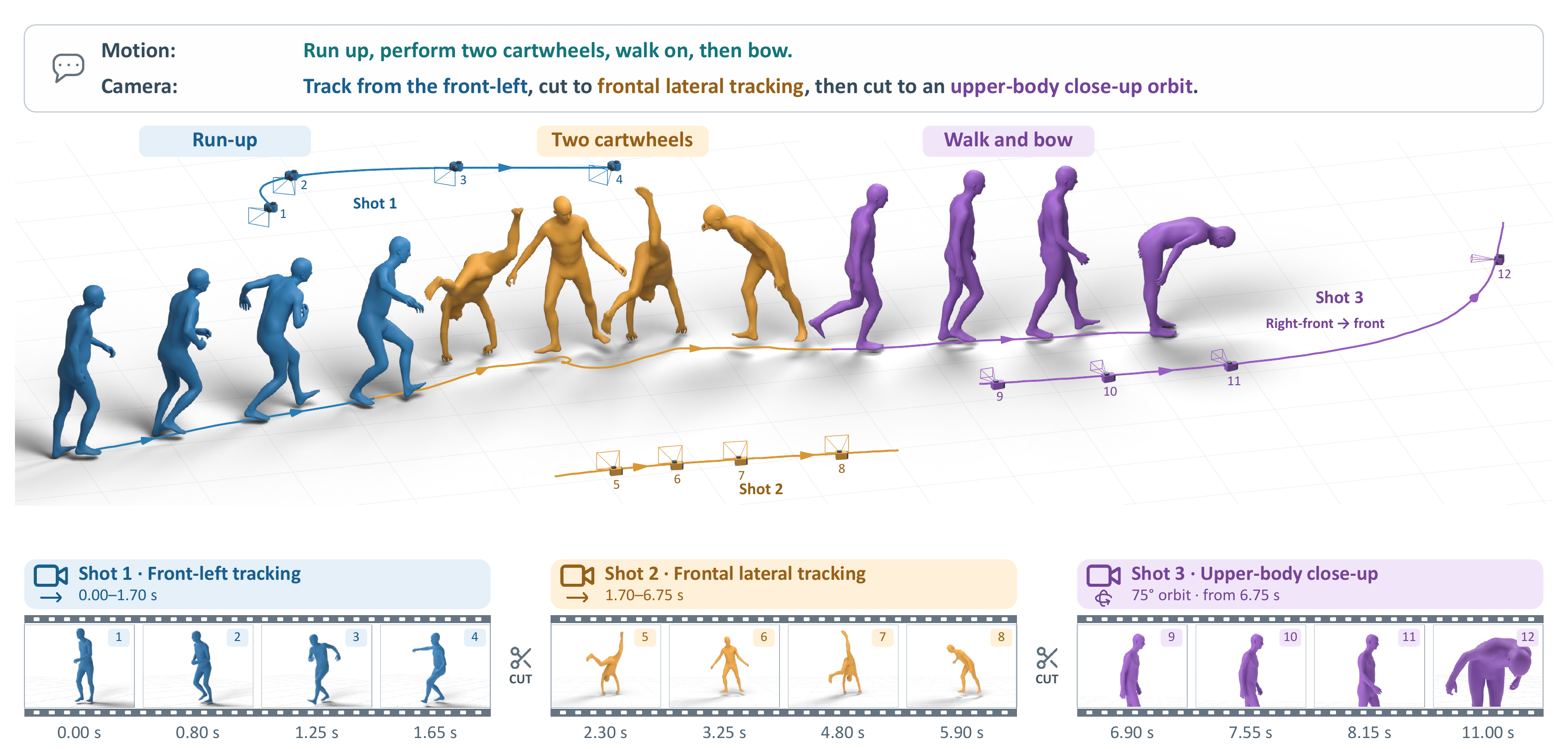}
    \captionsetup{hypcap=false}
    \captionof{figure}{
        \textbf{Joint human--camera generation with \ours{}.}
        From a motion prompt and a three-shot camera script,
        \ours{} generates one continuous human motion (top)
        and a camera trajectory per shot.
        The action continues across the two cuts,
        while the camera changes viewpoint and framing
        from full-body tracking to an upper-body close-up orbit.
        Bottom: rendered frames of each shot.
    }
    \captionsetup{hypcap=true}
    \label{fig:teaser}
\end{strip}


\begin{abstract}

Cinematic 3D performances require tightly coupling human motion with camera movement, part-level close-ups, and mid-action shot cuts. However, existing text-driven methods mostly generate human motion or camera trajectories separately and are restricted to single-shot, full-body framing.
To bridge this gap, we construct \textbf{MotionMontage}, a large-scale dataset of 269K human–camera sequences spanning 540 hours, featuring continuous camera movements, part-level close-ups, and multi-shot transitions. Combining procedural synthesis with 3D movie reconstructions, it pairs each sequence with geometry-grounded descriptions of both the action and cinematographic intent. 
Building on this dataset, we propose \textbf{MontageDiT}, a flow-matching diffusion transformer that jointly denoises 3D human motion and multi-shot camera trajectories on a shared time grid. By combining subject-centric coordinates, shot-masked attention, and image-space framing supervision, MontageDiT handles within-shot dynamics, part-level close-ups, and hard cuts in a single generation process. Experiments on joint and motion-conditioned generation show marked gains in trajectory realism, framing accuracy, and temporal smoothness. Project Page:  \url{https://yuchy-zhao.github.io/MotionMontage/}
\end{abstract}
\section{Introduction}
\label{sec:intro}

Cinematic 3D content, such as film previsualization, game cutscenes, and virtual production, depends on two intertwined elements: what the character does and how the audience sees it.
A director may slowly push in on a character's face as it turns around, cut to a close-up of a hand reaching for an object, and cut back to a wide shot as the character walks away.
Producing such a sequence today requires animating both the performer and the virtual camera by hand, which demands expertise and repeated iteration.

Text-to-motion models~\cite{guo2022humanml3d,tevet2023mdm,zhang2023t2mgpt,chen2023mld,jiang2023motiongpt,zhang2023remodiffuse,guo2024momask,pinyoanuntapong2024mmm,pinyoanuntapong2024bamm,dai2024motionlcm,li2025lamp,meng2025mardm,xiao2025motionstreamer,hymotion,shu2026mobius,zhao2026ardy} generate diverse 3D human motion from natural language, and camera generation methods~\cite{courant2024et,zhang2025gendop,kizil2025lamp,li2026cinematraj} synthesize camera paths from text, typically conditioned on a given character trajectory.
Recent work moves toward framing-aware and joint human--camera generation~\cite{courant2025pulpmotion,kizil2026auteur,cao2025uni3c}.
These methods, however, mostly treat camera planning as a post-hoc step or assume a single continuous shot with full-body framing.

Real cinematography breaks both assumptions.
First, \emph{close-ups target articulated, fast-moving body parts}.
When framing the head, hands, or feet, the camera tracks a small region, and small trajectory errors push the target out of the image; camera pose and focal length thus become tightly coupled with the skeletal articulation.
Second, \emph{cuts introduce deliberate viewpoint discontinuities while the action continues}.
Camera placement, scale, and viewing angle change abruptly at a cut, but the human motion must remain continuous across it.
Handling both requires reasoning jointly over the human motion and the multi-shot camera structure along the whole sequence.

\begin{figure*}[t]
    \centering
    \includegraphics[width=\textwidth]{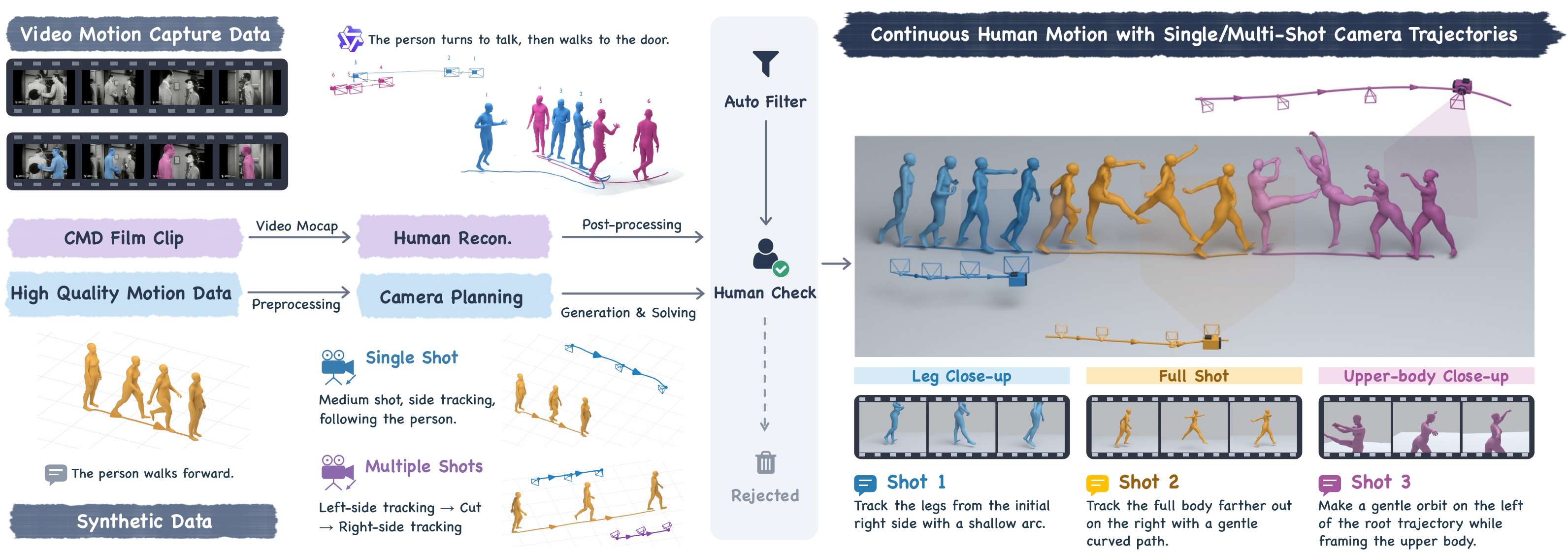}
    \caption{\textbf{Construction of MotionMontage.}
    \emph{Top left:} movie clips from CMD~\cite{bain2020cmd} are reconstructed into 3D human motion and camera trajectories.
    \emph{Bottom left:} captured HumanML3D~\cite{guo2022humanml3d} motions are paired with procedurally planned single- and multi-shot cameras.
    Samples from both sources pass automatic filtering and human checking.
    \emph{Right:} a three-shot sample with one continuous human motion, three camera trajectories, and per-shot camera descriptions.}
    \label{fig:dataset_pipeline}
\end{figure*}

Existing human--camera datasets~\cite{courant2024et,courant2025pulpmotion,kizil2026auteur,zhang2025gendop} consist mostly of single-shot clips with full-body framing and offer little supervision for close-ups or cuts.
We therefore build \textbf{MotionMontage}, a human--camera dataset of 269,431 sequences (539.8 hours) from two complementary sources: 168,927 synthesized sequences provide precise camera control and clean shot labels, and 100,504 sequences reconstructed from movies retain the rhythm of real film work.
It contains 18,485 multi-shot sequences with 20,784 hard cuts and 85,595 close-up samples, each paired with shot-aware descriptions of the action and the per-shot camera behavior.

On this dataset, we train \textbf{MontageDiT}, a rectified-flow model that generates 3D human motion and multi-shot camera trajectories from text (\cref{fig:teaser}).
It denoises a pre-trained Motion DiT and a shot-wise Camera DiT on a shared time grid, conditioning the camera on the current motion estimate at every step.
A shot-masked attention makes each cut a hard boundary for the camera while the shared motion keeps the shots coherent; an image-space framing loss keeps close-up targets in frame, and an angular dynamics loss with a temporal low-pass head suppresses jitter.

Our contributions are as follows:
\begin{itemize}
    \item \textbf{MotionMontage}, a large-scale human--camera dataset with continuous camera movement, close-ups, and shot cuts, combining procedural synthesis with movie reconstruction under shot-aware annotations.
    \item \textbf{MontageDiT}, a joint motion--camera generation model that handles within-shot camera motion, part-level close-ups, and hard cuts in a single sampling process.
    \item Experiments where MontageDiT surpasses DIRECTOR~\cite{courant2024et} in camera generation and PulpMotion~\cite{courant2025pulpmotion} in joint generation, ablating each module and two-stage sampling.
\end{itemize}

\section{Related Work}
\label{sec:related_work}

\paragraph{Human-centric camera generation.}
Text-guided camera generation has been studied with diffusion, autoregressive, and flow-matching models~\cite{lin2026aesop}.
CCD~\cite{jiang2024ccd} and DIRECTOR~\cite{courant2024et} generate camera trajectory from text through character-relative representations or character-trajectory conditioning, while DataDoP~\cite{zhang2025gendop} decodes trajectories autoregressively from text and an optional RGB-D frame.
Pulp Motion~\cite{courant2025pulpmotion} generates human motion and camera trajectory jointly, using projected body joints as an auxiliary modality to represent framing.
Auteur~\cite{kizil2026auteur} expresses shot size, viewpoint, and screen placement as actor-relative framing programs.
These methods frame the full body or the actor as a whole; close-ups that follow local actions receive little explicit support.
We condition the camera on articulated motion and supervise the image-space placement and scale of the body region named in the text.

\paragraph{Multi-shot camera planning.}
Multi-shot cinematography requires continuous camera motion within shots and discrete viewpoint changes at cuts~\cite{kara2025shotadapter,meng2025holocine}.
Classical methods plan camera paths and transitions from scene geometry and cinematographic rules~\cite{lino2010realtime,lino2024flight}.
DanceCamAnimator~\cite{wang2024dancecamanimator} generates camera keyframes and in-between motion from music and dance, supporting both smooth shots and abrupt switches.
ShotVerse~\cite{yang2026shotverse} interprets global and per-shot text with a vision--language model and decodes multi-shot trajectories autoregressively in a shared coordinate system.
None of these methods generates the human motion together with the multi-shot cameras.
MontageDiT generates both, so the action stays continuous across cuts while the camera changes viewpoint and framing.

\paragraph{Camera trajectory datasets.}
Recent datasets pair camera geometry with descriptions of filming intent and of the filmed subject~\cite{lin2025understanding}.
E.T.~\cite{courant2024et} recovers camera and character trajectories from movies and annotates their relationship, and DataDoP~\cite{zhang2025gendop} provides real shots with RGB-D observations and descriptions of motion and directorial intent.
PulpMotion~\cite{courant2025pulpmotion} pairs articulated human motion with camera trajectories and captions for both, and Auteur~\cite{kizil2026auteur} combines procedural and reconstructed data with actor-relative framing labels.
ShotVerse-Bench~\cite{yang2026shotverse} offers globally aligned multi-shot trajectories with hierarchical captions, but without human motion.
MotionMontage additionally preserves shot structure and labels shot size~\cite{rao2020unified}, body region, and transitions (\cref{tab:dataset-comparison}).

\section{MotionMontage Dataset}
\label{sec:dataset}

\begin{table*}[t]
\centering
\begingroup
\definecolor{MMTYesColor}{HTML}{176642}
\definecolor{MMTNoColor}{HTML}{B4B4B4}
\definecolor{MMTRow}{HTML}{F0F1FA}
\definecolor{MMTTotalRow}{HTML}{DEDFF4}
\def\MMTYes{\textcolor{MMTYesColor}{\ding{51}}}
\def\MMTNo{\textcolor{MMTNoColor}{\ding{55}}}
\def\MMTNA{\textemdash}
\caption[Comparison of human motion and camera trajectory datasets]{%
Comparison of camera-trajectory, human-motion and multi-shot datasets in terms of
modality coverage, shot attributes and scale.

\MMTYes: documented presence; \MMTNo: not provided in the described dataset;
\MMTNA: unverified due to unreleased datasets, or unreported. MotionMontage is the only dataset
that pairs camera trajectories and humanmotion, each with captions, while covering multi-shot and close-up compositions. }
\label{tab:dataset-comparison}
\small
\setlength{\tabcolsep}{5pt}
\begin{tabular}{l*{6}{c}*{3}{r}}
\toprule
& \multicolumn{2}{c}{\textbf{Camera}}
& \multicolumn{2}{c}{\textbf{Human}}
& \multicolumn{2}{c}{\textbf{Shot attributes}}
& \multicolumn{3}{c}{\textbf{Scale}} \\
\cmidrule(lr){2-3}\cmidrule(lr){4-5}\cmidrule(lr){6-7}\cmidrule(lr){8-10}
\textbf{Dataset}
& Traj. & Caption & Motion & Caption & Multi-shot & Close-up
& \multicolumn{1}{c}{Hours} & \multicolumn{1}{c}{Frames} & \multicolumn{1}{c}{Samples} \\
\midrule
RealEstate10K~\cite{zhou2018stereo}         & \MMTYes & \MMTNo  & \MMTNo  & \MMTNo  & \MMTNo  & \MMTNo  & 121   & 11.0M & 79.0K  \\
DynPose100K~\cite{rockwell2025dynamic}      & \MMTYes & \MMTNo  & \MMTNo  & \MMTNo & \MMTNo  & \MMTYes & 157   & 6.8M  & 100.0K \\
DataDoP~\cite{zhang2025gendop}             & \MMTYes & \MMTYes & \MMTNo  & \MMTNo  & \MMTNo  & \MMTYes & 113   & 11.0M & 29.0K  \\
\midrule
KIT-ML~\cite{plappert2016kit}              & \MMTNo  & \MMTNo  & \MMTYes & \MMTYes & \MMTNo  & \MMTNo  & 12    & 0.8M  & 4.0K   \\
HumanML3D~\cite{guo2022humanml3d}        & \MMTNo  & \MMTNo  & \MMTYes & \MMTYes & \MMTNo  & \MMTNo  & 29    & 2.0M  & 14.0K  \\
Motion-X++~\cite{zhang2025motionxplusplus} & \MMTYes & \MMTNo  & \MMTYes & \MMTYes & \MMTNo  & \MMTYes & 181   & 19.5M & 120.0K \\
\midrule
E.T.~\cite{courant2024et}                  & \MMTYes & \MMTYes & \MMTYes & \MMTNo  & \MMTNo  & \MMTYes & 120   & 11.0M & 115.0K \\
PulpMotion~\cite{courant2025pulpmotion}    & \MMTYes & \MMTYes & \MMTYes & \MMTYes & \MMTNo  & \MMTYes & 314   & 22.0M & 193.0K \\
Auteur~\cite{kizil2026auteur}              & \MMTYes & \MMTYes & \MMTYes & \MMTYes & \MMTNo  & \MMTYes & \MMTNA & 2.7M & 34.0K  \\
\midrule
MovieShots~\cite{rao2020unified}           & \MMTNo  & \MMTNo  & \MMTNo  & \MMTNo  & \MMTNo  & \MMTYes & 51.4  & \MMTNA & 46,857 \\
ShotVerse-Bench~\cite{yang2026shotverse}   & \MMTYes & \MMTYes & \MMTNo  & \MMTNA & \MMTYes & \MMTYes & 31.3  & 12.0M & 20.5K  \\
\midrule
\rowcolor{MMTTotalRow}
\textbf{MotionMontage} & \MMTYes & \MMTYes & \MMTYes & \MMTYes & \MMTYes & \MMTYes & \textbf{539.8} & \textbf{42.0M} & 269.4K \\
\bottomrule
\end{tabular}
\endgroup
\end{table*}

MotionMontage is designed to supervise two decisions that existing datasets~\cite{courant2024et,courant2025pulpmotion,zhang2025gendop} rarely cover: when to change the viewpoint, and which body region and shot size to frame in each shot.
It combines procedural synthesis with reconstruction from movies.
Each sample pairs human motion with frame-aligned camera parameters and corresponding textual descriptions, together with available shot-level annotations.
\Cref{fig:dataset_pipeline} illustrates the construction pipeline.

\subsection{Dual-Source Data Construction}
\label{sec:data_construction}

MotionMontage is built from two sources.
Procedural synthesis provides clean motion, exact camera parameters, and precise shot labels, while reconstruction from movies preserves the authenticity of real cinematography.

\paragraph{Procedural synthesis.}
We take motions from HumanML3D~\cite{guo2022humanml3d} without modification and plan cameras in a common coordinate frame.
Across shots, the human follows the original motion timeline, while the camera either cuts to a new viewpoint or transitions continuously.
Camera trajectories are generated in two ways.
\emph{Predefined programs} implement common filming patterns, such as lateral tracking, orbiting, push-in and pull-back, head close-up arcs, hand tracking, and fixed shot sequences (\eg, full body $\to$ feet $\to$ full body).
Camera positions, orientations, and distances are computed from the motion and the spatial extent of the target region, so each program adapts to the motion.
\emph{Compositional planning} extends these patterns, following the motion-program and framing abstractions of LAMP~\cite{kizil2025lamp} and Auteur~\cite{kizil2026auteur}.
A rule-based planner samples compatible shot sizes, body regions, camera movements, viewpoints, focal lengths, and transitions under length and duration constraints.
The resulting storyboard is compiled into positional, aiming, and optical constraints, which a solver combines with the per-frame body geometry to compute camera poses and intrinsics under framing and smoothness constraints.
This yields richer combinations of local framing, cuts, and dissolves.
Details are given in the supplementary material.

\paragraph{Reconstruction from movies.}
We select clips from Condensed Movies~\cite{bain2020cmd} and extract valid person intervals by detection, tracking, and identity association.
We use FlowHMR~\cite{wang2026flowhmr} to reconstruct human motion.
Within each continuous segment, camera-to-world transforms derived from the paired camera-space and world-space HMR outputs place the human and camera in a shared world frame.

We compare our stored reconstructions with PulpMotion~\cite{courant2025pulpmotion} on \textbf{887 matched intervals from 765 source videos}, pairing the same person and time interval.
All four metrics---world-joint jerk (WJ), root jerk (RJ), NME, and PCK@0.10---use this same cohort and source-video-equal averaging.
Our reconstructions achieve lower world-joint jerk (50.05 vs.\ 153.19), root jerk (39.38 vs.\ 121.25), and NME (0.0482 vs.\ 0.0747), together with higher PCK@0.10 (93.12\% vs.\ 80.15\%).
These results indicate smoother reconstructed motion and closer agreement with the detected 2D human keypoints in the source videos.
The reconstruction-quality comparison table is provided in the supplementary material.

\subsection{Geometry-Grounded, Shot-Aware Annotation}
\label{sec:annotation}

Annotations describe the human action, the camera behavior and their relation.
For synthetic data, we keep the original HumanML3D action descriptions.
For reconstructed data, Qwen~\cite{qwenproject} receives renderings of the recovered motion from fixed viewpoints, together with joint-based measurements, and describes the main actions and their order.

Camera descriptions are derived from the final camera trajectories, using translation, rotation, and camera-local movement directions.
Both sources represent shot intervals, body-region framing, shot size, and boundary status in a common structure.
Descriptions follow the temporal order of the available shot records (\cref{fig:dataset_pipeline}, right).

\subsection{Statistics}
\label{sec:data_curation}

MotionMontage contains \textbf{269,431 sequences} (168,927 synthetic and 100,504 reconstructed) with 42.0M frames, totaling 539.8 hours and 7.21\,s per sequence on average.
The \textbf{synthetic subset} (320.7 hours) contains 14,508 sequences labeled as close-up or extreme close-up (8.6\%), including 8,483 with cuts, and 26,025 with multi-stage camera motion within a shot.
It also films the same performance under several configurations, providing paired supervision for framing and shot choices.
The \textbf{reconstructed subset} (219.1 hours) complements synthetic filming configurations with real movie performances and camera work, and provides 71,087 close-up candidate sequences, which are automatically annotated using the same shot-size categories as the synthetic subset.
As shown in \cref{tab:dataset-comparison}, MotionMontage combines captioned human--camera pairs with multi-shot structure and local framing annotations from complementary sources.
\section{Method}
\label{sec:method}

\begin{figure*}[t]
  \centering
  \includegraphics[width=\linewidth]{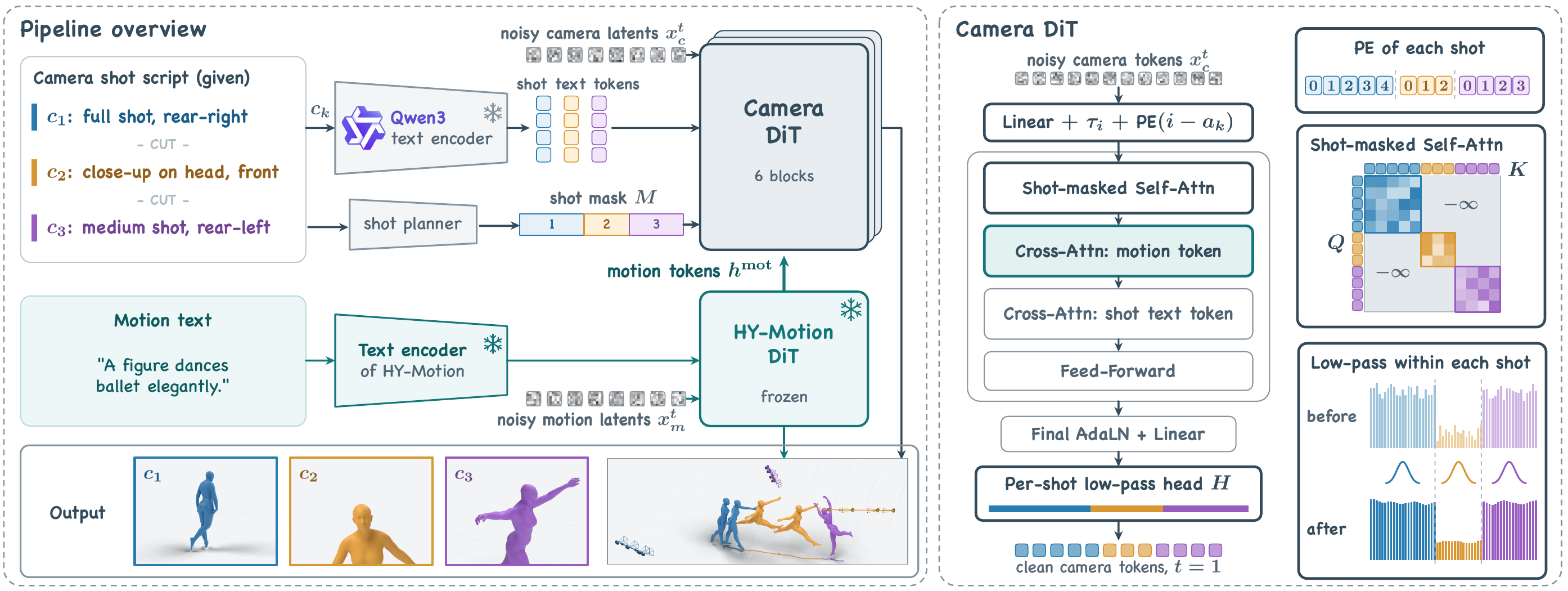}
  \caption{\textbf{Overview of \ours.}
  \emph{Left:} given a motion prompt and a camera shot script, the frozen Motion DiT (\hy{}) and the Camera DiT are denoised on a shared time grid.
  At every step, the current motion estimate is split by shot and passed to the Camera DiT as motion tokens, which generates one camera trajectory per shot.
  \emph{Right:} the Camera DiT.
  Positional encodings restart at each cut, shot-masked attention blocks attention across cuts, and a low-pass head smooths the output within each shot.}
  \label{fig:pipeline}
\end{figure*}

\ours{} generates a human motion and its multi-shot camera trajectories from text in a single sampling process (\cref{fig:pipeline}).
Its design follows from the two challenges in \cref{sec:intro}.
To frame fast-moving body parts, the camera must see the articulated motion as it forms; we therefore denoise a pre-trained Motion DiT and a Camera DiT on a shared time grid, conditioning the camera on the current motion estimate at every step.
To cut while the action continues, cuts must be discontinuous for the camera but not for the body; we therefore separate shots only inside the Camera DiT, while all shots share one continuous motion.

\subsection{Problem Formulation}
\label{sec:formulation}

\paragraph{Task.}
Given a motion prompt $c_m$ and a camera script of $K$ shots $\{(c_k, [a_k, b_k))\}_{k=1}^{K}$, where $c_k$ describes shot $k$ and $[a_k, b_k)$ is its frame interval, \ours{} generates a continuous human motion $\x_m \in \mathbb{R}^{N\times 201}$ and a camera trajectory $\x_c^{k} \in \mathbb{R}^{L_k\times 10}$ for each shot, with $L_k = b_k - a_k$.

\paragraph{Representation.}
Motion follows the \hy{}~\cite{hymotion} representation, from which forward kinematics yields the pelvis $\mathbf{p}_i$ and joints $\mathbf{J}_i \in \mathbb{R}^{22\times 3}$ at frame $i$.
Each camera frame is expressed relative to the subject,
\begin{equation}
  \x_{c,i} = \big[\, \mathbf{C}_i - \mathbf{p}_i,\;\; \mathrm{r6d}(\mathbf{R}_i),\;\; \phi_i \,\big],
  \label{eq:camera}
\end{equation}
where $\mathbf{C}_i$, $\mathbf{R}_i$, and $\phi_i$ denote the camera center, rotation, and vertical field of view.

\paragraph{Flow matching.}
Both modalities are modeled with rectified flow~\cite{lipman2023flow,liu2023flow}.
A network predicts the velocity $\mathbf{v}$ of the interpolation $\x^{t} = (1-t)\veps + t\x^{1}$, which also yields a one-step clean estimate
\begin{equation}
  \hat{\x} = \x^{t} + (1-t)\,\mathbf{v}.
  \label{eq:fm}
\end{equation}

\subsection{Joint Motion--Camera Generation}
\label{sec:sync}

\paragraph{Joint sampling.}
Motion and camera are denoised on a shared time grid.
At each step $t \to t'$, the Motion DiT, instantiated with the pre-trained \hy{}~\cite{hymotion}, predicts the motion velocity $\mathbf{v}_m$.
From it we obtain the clean estimate $\hat{\x}_m$ by \cref{eq:fm} and its skeleton $(\hat{\mathbf{p}}, \hat{\mathbf{J}})$ by forward kinematics.
Restricting these quantities to shot $k$ gives the motion reference
\begin{equation}
  \mathcal{M}_t^{k} = \big\{\x_m^{t},\, \hat{\x}_m,\, \hat{\mathbf{p}},\, \hat{\mathbf{J}}\big\}_{[a_k, b_k)},
  \label{eq:ref}
\end{equation}
and both branches advance by one Euler step:
\begin{equation}
\begin{aligned}
  \x_m^{t'}   &= \x_m^{t} + (t'-t)\,\mathbf{v}_m, \\
  \x_c^{k,t'} &= \x_c^{k,t} + (t'-t)\,\mathbf{v}_\theta\big(\x_c^{k,t}, t, \mathcal{M}_t^{k}, c_k\big).
\end{aligned}
  \label{eq:euler}
\end{equation}
The camera thus observes the motion at a matching noise level and follows the body from its coarse trajectory to its fine pose.
Information flows only from motion to camera, which preserves the motion quality of \hy{}; \emph{joint} thus denotes one synchronized sampling process rather than adapting the performance to the camera (see \cref{sec:ablation} for a two-stage comparison).

\paragraph{Time-aligned training.}
To match this setting during training, we sample $t_c \sim \mathcal{U}(0,1)$ and set the motion time to $t_m = t_c$ with probability $\rho$ and to $t_m = 1$ otherwise.
The motion reference is built from the noised ground-truth motion $\x_m^{t_m}$ by one Motion DiT pass, as at inference.
We linearly increase $\rho$ from $0$ to $0.8$ over the first 1k iterations, so that the Camera DiT first learns from clean motion and then from imperfect estimates.
Because clean motion remains in the training distribution, the same model also performs motion-conditioned generation, where $\mathcal{M}^k$ is computed from a given motion.

\subsection{Shot-Wise Camera DiT}
\label{sec:camdit}

\paragraph{Shot-wise encoding and masking.}
Let $s(i)$ denote the shot index of frame $i$.
Each frame is embedded with its local frame index $i - a_{s(i)}$ and shot phase $\tau_i = (i - a_{s(i)}) / L_{s(i)}$, and the shot duration $L_{s(i)}$ enters the global modulation.
In addition, every attention layer adds a shot mask to its logits,
\begin{equation}
  M_{ij} =
  \begin{cases}
    0, & s(i) = s(j), \\
    -\infty, & \text{otherwise},
  \end{cases}
  \label{eq:shotmask}
\end{equation}
so that a camera frame attends only to the camera, motion, and text tokens of its own shot.
A cut is therefore a hard boundary for the camera, while coherence across shots is inherited from the shared continuous motion.

\paragraph{Motion and text conditions.}
Motion tokens are computed from the estimated skeleton in $\mathcal{M}_t^{k}$,
\begin{equation}
  \mathbf{h}^{\mathrm{mot}}_i = \mathrm{MLP}\big([\hat{\mathbf{p}}_i,\; \hat{\mathbf{J}}_i - \hat{\mathbf{p}}_i,\; \dot{\hat{\mathbf{p}}}_i]\big) + \mathrm{PE}(i),
  \label{eq:motion_enc}
\end{equation}
which encode the position, pose, and velocity of the subject.
Each of the 6 transformer blocks consists of shot-masked self-attention, cross-attention to the motion tokens, cross-attention to the text tokens, and a feed-forward layer.
Token-level Qwen3~\cite{qwen} features of $c_k$ serve as keys and values in the text cross-attention and provide local cues such as the target body part and the camera movement.
The pooled CLIP~\cite{radford2021clip} embedding of $c_k$ captures global properties such as shot size and style; with the shot duration and time steps $(t_c, t_m)$, it modulates every sub-layer via AdaLN~\cite{peebles2023dit}.

\paragraph{Temporal low-pass head.}
To suppress jitter, the network output $\tilde{\mathbf{v}}$ is converted to a clean estimate, filtered, and mapped back to a velocity:
\begin{equation}
  \mathbf{v}_\theta = \frac{\mathcal{H}\big(\x_c^{t} + (1-t)\,\tilde{\mathbf{v}}\big) - \x_c^{t}}{1-t},
  \label{eq:lowpass}
\end{equation}
where $\mathcal{H}$ is a learnable temporal convolution with symmetric, non-negative, normalized kernels, applied within each shot.
Smoothness is thus enforced by construction; accordingly, the initial camera noise is sampled with temporal correlation.

\subsection{Training Objectives}
\label{sec:loss}

The Camera DiT is trained with
\begin{equation}
  \mathcal{L} = \mathcal{L}_{\mathrm{flow}} + \lambda_{\mathrm{frame}}\,\mathcal{L}_{\mathrm{frame}} + \lambda_{\mathrm{dyn}}\,\mathcal{L}_{\mathrm{dyn}},
  \label{eq:total}
\end{equation}
where $\mathcal{L}_{\mathrm{flow}} = \|\mathbf{v}_\theta - (\x_c^{1} - \veps)\|_2^2$ is the flow-matching loss.
The other two terms are computed on the clean estimate $\hat{\x}_c$ (\cref{eq:fm}) and weighted by $t^2$, so that they mainly act when the estimate is reliable.
$\ell(\cdot)$ denotes the smooth-$\ell_1$ penalty on a residual, averaged over frames.

\paragraph{Framing loss.}
Trajectory regression alone does not guarantee that the subject is properly framed; in a close-up, small errors push the target out of the image.
We therefore supervise the composition in image space.
The target joints $\{\mathbf{J}_j\}$ and their weights $\{w_j\}$ are determined by the subject named in $c_k$ (\eg, \emph{face} or \emph{full body}).
Projecting them with predicted and ground-truth cameras gives $\mathbf{u}_j$ and $\mathbf{u}_j^{\star}$; we define
\begin{equation}
\begin{aligned}
  \mathcal{L}_{\mathrm{proj}} = \;&\textstyle\sum_j w_j\, \ell(\mathbf{u}_j - \mathbf{u}_j^{\star}) + \ell(\bar{\mathbf{u}} - \bar{\mathbf{u}}^{\star}) \\
  &+ \ell(\log\sigma_u - \log\sigma_u^{\star}),
\end{aligned}
  \label{eq:framing}
\end{equation}
where $\bar{\mathbf{u}}$ and $\sigma_u$ are the weighted centroid and spread of the projected targets.
The three terms supervise target placement, centering, and shot size, respectively.
Once a target leaves the image, however, its projection no longer provides a useful gradient.
For close shots, we therefore also align the unit rays $\mathbf{d}_j$ and $\mathbf{d}_j^{\star}$ from the camera to each target,
\begin{equation}
  \mathcal{L}_{\mathrm{ray}} = \textstyle\sum_j w_j\, \ell\big( \angle(\mathbf{d}_j, \mathbf{d}_j^{\star}) \,/\, \tan(\phi^{\star}/2) \big),
  \label{eq:ray}
\end{equation}
which stays informative off-screen and is normalized by the field of view.
The framing loss is $\mathcal{L}_{\mathrm{frame}} = \mathcal{L}_{\mathrm{proj}} + \mathcal{L}_{\mathrm{ray}}$.

\paragraph{Dynamics loss.}
We match the angular velocity $\bm{\omega}_i = \log(\mathbf{R}_{i+1}\mathbf{R}_i^{\top})^{\vee}$ and angular acceleration $\bm{\alpha}_i = \bm{\omega}_{i+1} - \bm{\omega}_i$ of the camera to the ground truth,
\begin{equation}
  \mathcal{L}_{\mathrm{dyn}} = \ell(\bm{\omega} - \bm{\omega}^{\star}) + \ell(\bm{\alpha} - \bm{\alpha}^{\star}).
  \label{eq:dyn}
\end{equation}
Matching these quantities, rather than minimizing them, suppresses jitter while preserving deliberate fast pans.

\section{Experiments}
\label{sec:experiments}

\begin{table*}[t]
	\centering
	\caption{\textbf{Quantitative results on the \data{} test set.}
		Top: single-shot samples, on which the baselines can be evaluated; middle: multi-shot samples (4,815 sequences, 10,755 shots); bottom: full test set.
		$^{*}$: camera generation from the GT motion, compared with DIRECTOR; PulpMotion is compared with joint generation; bold: best per pair.
		Camera R@3: CLaTr text-to-trajectory retrieval; FD$_\text{Frm}$: FD$_\text{Framing}$ ($\times10^{2}$); Out: out-of-frame rate (\%); $\rightarrow$: closer to GT is better.}
	\label{tab:main}
	\footnotesize
	\setlength{\tabcolsep}{3.5pt}
	\begin{tabularx}{\textwidth}{l*{4}{Y}cYcc*{4}{Y}}
		\toprule
		& \multicolumn{6}{c}{Motion}
		& \multicolumn{4}{c}{Camera}
		& \multicolumn{2}{c}{Framing} \\
		\cmidrule(lr){2-7}\cmidrule(lr){8-11}\cmidrule(l){12-13}
		Method
		& FID$\downarrow$ & R@1$\uparrow$ & R@2$\uparrow$
		& R@3$\uparrow$ & MM-Dist$\downarrow$ & Div.$\rightarrow$
		& FD$_\text{CLaTr}\!\downarrow$ & CLaTr-S$\uparrow$
		& Cov.$\uparrow$ & R@3$\uparrow$
		& FD$_\text{Frm}\!\downarrow$ & Out$\downarrow$ \\
		\midrule
		
		\multicolumn{13}{@{}l}{\textit{Single-shot test set}} \\
		\textcolor{gray}{GT}
		& \textcolor{gray}{0.001} & \textcolor{gray}{51.86}
		& \textcolor{gray}{71.81} & \textcolor{gray}{81.45}
		& \textcolor{gray}{2.961} & \textcolor{gray}{9.607}
		& \textcolor{gray}{0} & \textcolor{gray}{90.60}
		& \textcolor{gray}{1.000} & \textcolor{gray}{95.44}
		& \textcolor{gray}{0} & \textcolor{gray}{0.000} \\
		DIRECTOR~\cite{courant2024et}
		& -- & -- & -- & -- & -- & --
		& 14.85 & 71.67 & 0.708 & 93.60
		& 0.08 & 0.587 \\
		\rowcolor{oursrow}
		\ours{}$^{*}$
		& -- & -- & -- & -- & -- & --
		& \textbf{2.55} & \textbf{89.59} & \textbf{0.939} & \textbf{94.35}
		& \textbf{0.01} & \textbf{0.001} \\
		\addlinespace[3pt]
		PulpMotion~\cite{courant2025pulpmotion}
		& 2.724 & 28.29 & 44.26 & 55.04 & 4.551 & 8.342
		& 53.09 & 77.99 & 0.530 & 94.10
		& 70.03 & 4.768 \\
		\rowcolor{oursrow}
		\ours{}
		& \textbf{0.228} & \textbf{50.66} & \textbf{70.39}
		& \textbf{80.27} & \textbf{3.067} & \textbf{9.432}
		& \textbf{16.07} & \textbf{80.95}
		& \textbf{0.775} & \textbf{96.26}
		& \textbf{2.32} & \textbf{0.045} \\
		\midrule
		
		\multicolumn{13}{@{}l}{\textit{Multi-shot test set}} \\
		\textcolor{gray}{GT}
		& \textcolor{gray}{0.001} & \textcolor{gray}{50.39}
		& \textcolor{gray}{69.96} & \textcolor{gray}{79.99}
		& \textcolor{gray}{3.017} & \textcolor{gray}{9.534}
		& \textcolor{gray}{0} & \textcolor{gray}{81.94}
		& \textcolor{gray}{1.000} & \textcolor{gray}{71.26}
		& \textcolor{gray}{0} & \textcolor{gray}{0.022} \\
		\rowcolor{oursrow}
		\ours{}$^{*}$
		& -- & -- & -- & -- & -- & --
		& 3.82 & 81.33 & 0.906 & 73.35
		& 0.13 & 0.101 \\
		\rowcolor{oursrow}
		\ours{}
		& 0.321 & 49.48 & 68.68 & 78.42 & 3.143 & 9.167
		& 7.06 & 77.59 & 0.849 & 62.62
		& 2.93 & 0.145 \\		
		\midrule
		
		\multicolumn{13}{@{}l}{\textit{Full test set}} \\
		\textcolor{gray}{GT}
		& \textcolor{gray}{0.001} & \textcolor{gray}{51.57}
		& \textcolor{gray}{71.53} & \textcolor{gray}{81.31}
		& \textcolor{gray}{2.973} & \textcolor{gray}{9.613}
		& \textcolor{gray}{0} & \textcolor{gray}{87.10}
		& \textcolor{gray}{1.000} & \textcolor{gray}{87.29}
		& \textcolor{gray}{0} & \textcolor{gray}{0.006} \\
		\rowcolor{oursrow}
		\ours{}$^{*}$
		& -- & -- & -- & -- & -- & --
		& 2.28 & 86.26 & 0.924 & 87.38
		& 0.06 & 0.026 \\
		\rowcolor{oursrow}
		\ours{}
		& 0.243 & 50.53 & 70.14 & 80.00 & 3.085 & 9.373
		& 8.91 & 79.60 & 0.800 & 82.92
		& 2.33 & 0.069 \\
		\bottomrule
	\end{tabularx}
\end{table*}

\subsection{Experimental Setup}
\label{sec:setup}

\paragraph{Generation modes.}
A single trained \ours{} is evaluated in two modes.
In \emph{joint generation}, it generates the human motion and the per-shot cameras from a motion prompt and a camera script.
In \emph{motion-conditioned generation}, only the cameras are generated, with $\mathcal{M}^k$ (\cref{eq:ref}) computed from the ground-truth motion; this isolates camera control from motion errors.

\paragraph{Implementation details.}
The Motion DiT is the pre-trained \hy{}~\cite{hymotion} and is kept frozen.
The Camera DiT has 6 blocks of width 256 with 8 attention heads and is trained from scratch for 30 epochs on 4 GPUs with a batch size of 128, using AdamW~\cite{loshchilov2019adamw} with a learning rate of $2\times10^{-4}$ and cosine decay.
Both branches use the same 50-step Euler sampler. \hy{} is sampled with classifier-free guidance at a scale of 5, while the Camera DiT is sampled without guidance.

\paragraph{Metrics.}
\emph{Motion:} we use the HumanML3D evaluator~\cite{guo2022humanml3d} and report FID, R-Precision (R@$k$), MM-Dist, and Diversity.
\emph{Camera:} following E.T.~\cite{courant2024et}, we report FD$_\text{CLaTr}$ for realism, CLaTr-Score and retrieval R@3 for text alignment, and Coverage, using a CLaTr evaluator retrained on the \data{} training split to match our caption style.
As these embedding-based metrics are insensitive to high-frequency jitter, we also report the camera angular acceleration (AA, $^\circ/\text{s}^2$) and angular jerk (AJ, $^\circ/\text{s}^3$) within each shot.
\emph{Framing:} following PulpMotion~\cite{courant2025pulpmotion}, we report FD$_\text{Framing}$, the Fr\'echet distance between joint projections under the generated and ground-truth cameras.
To better reflect close-ups, we check whether the body part named in each shot description (rather than the whole body) is in frame, and report its out-of-frame rate over all frames (Out) and its in-frame rate on close shots (In).
\emph{Multi-shot:} the same metrics are computed per shot with its shot-level description (AA/AJ exclude cuts).

\paragraph{Baselines.}
We compare joint generation with PulpMotion~\cite{courant2025pulpmotion}, which generates human motion and camera together from text, and camera generation with DIRECTOR~\cite{courant2024et}.
Both baselines are retrained on the \data{} training split; for PulpMotion, we also fix several issues in the official implementation.
Both support only single shots and are evaluated on the single-shot test samples.

\subsection{Comparison with Baselines}
\label{sec:main}

\paragraph{Camera generation.}
DIRECTOR generates the camera from the caption and the character's root (pelvis) trajectory, without the field of view; unlike \ours{}$^{*}$, it sees neither the body pose nor the body part to be framed.
Given the ground-truth motion, \ours{}$^{*}$ outperforms DIRECTOR on all camera and framing metrics (\cref{tab:main}, top), reducing FD$_\text{CLaTr}$ from 14.85 to 2.55 and raising CLaTr-Score from 71.67 to 89.59.
Unable to aim at a specific body part, DIRECTOR loses its target more often (0.59\% vs.\ 0.001\%).

\begin{figure*}[t]
	\centering
	\definecolor{ShotA}{HTML}{2B7A8C}%
	\definecolor{ShotB}{HTML}{D9822B}%
	\definecolor{ShotC}{HTML}{7B4FB0}%
	\newcommand{\cut}{\,\textcolor{gray}{\textit{/\,cut\,/}}\,}%
	\newcommand{\pr}[1]{\textbf{#1:}~}%
	\newlength{\qgut}\setlength{\qgut}{0.9em}%
	\newlength{\qcw}\setlength{\qcw}{\dimexpr\textwidth-\qgut\relax}%
	\newlength{\qpw}\setlength{\qpw}{\dimexpr(\qcw-0.015\textwidth)/2\relax}%
	\newcommand{\qlabel}[1]{\makebox[\qgut][l]{\raisebox{-.5\height}{\rotatebox{90}{\scriptsize #1}}}}%
	\qlabel{PulpMotion}\raisebox{-.5\height}{\includegraphics[width=\qcw]{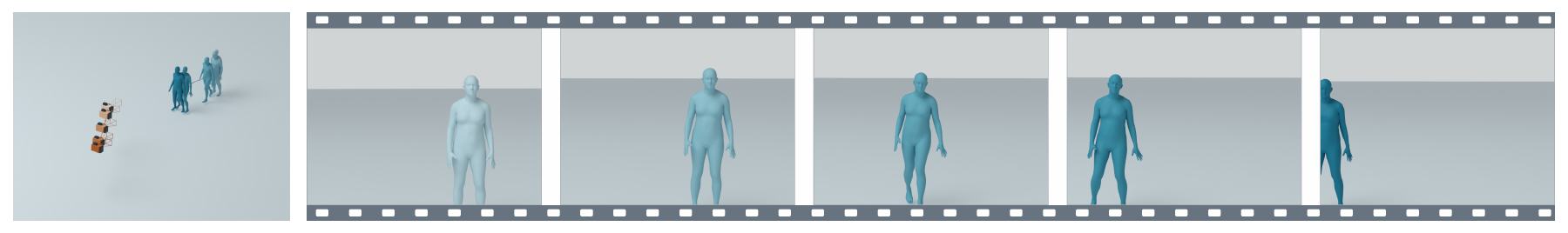}}\\[0.1em]
	\qlabel{\ours{}}\raisebox{-.5\height}{\includegraphics[width=\qcw]{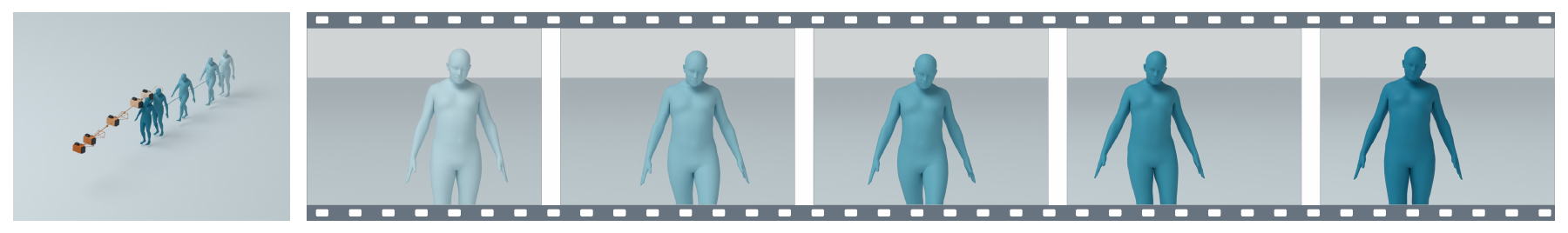}}\\[0.15em]
	\hspace*{\qgut}\parbox{\qcw}{\centering
		{\footnotesize (a) Single-shot comparison.}\enspace
		{\scriptsize\pr{Motion}A person walks forward.\enspace
			\pr{Camera}Upper-body medium shot from the front-right, moving right while panning left.}}\\[0.3em]
	\hspace*{\qgut}%
	\begin{minipage}[t]{\qpw}
		\centering
		\includegraphics[width=\linewidth]{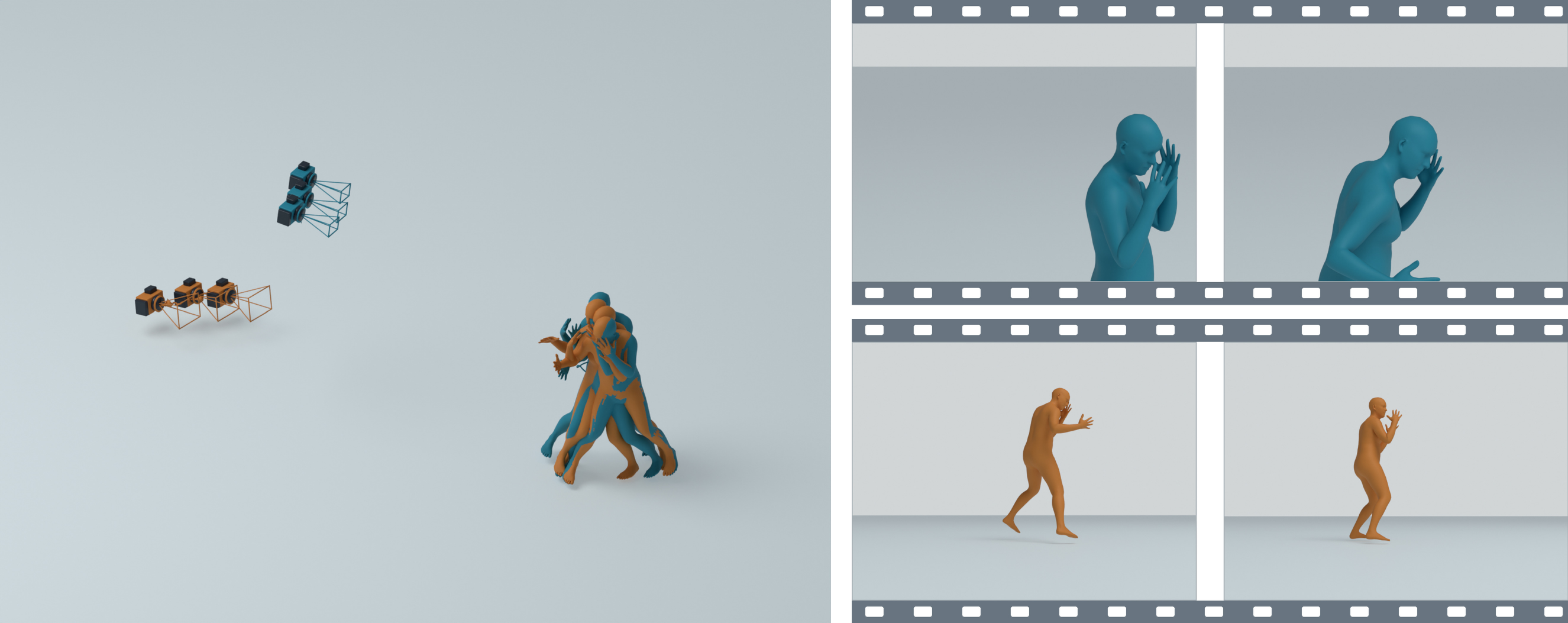}\\[0.2em]
		{\scriptsize\begin{minipage}[t][3.9\baselineskip][t]{\linewidth}\raggedright
				\pr{Motion}A person practices boxing.\\
				\pr{Camera}\textcolor{ShotA}{Head close-up from the right, moving right, down, and back}\cut\textcolor{ShotB}{full shot from the right, moving right, up, and forward}.
		\end{minipage}}\\
		\centering\footnotesize (b) Two-shot generation (\ours{})
	\end{minipage}\hfill
	\begin{minipage}[t]{\qpw}
		\centering
		\includegraphics[width=\linewidth]{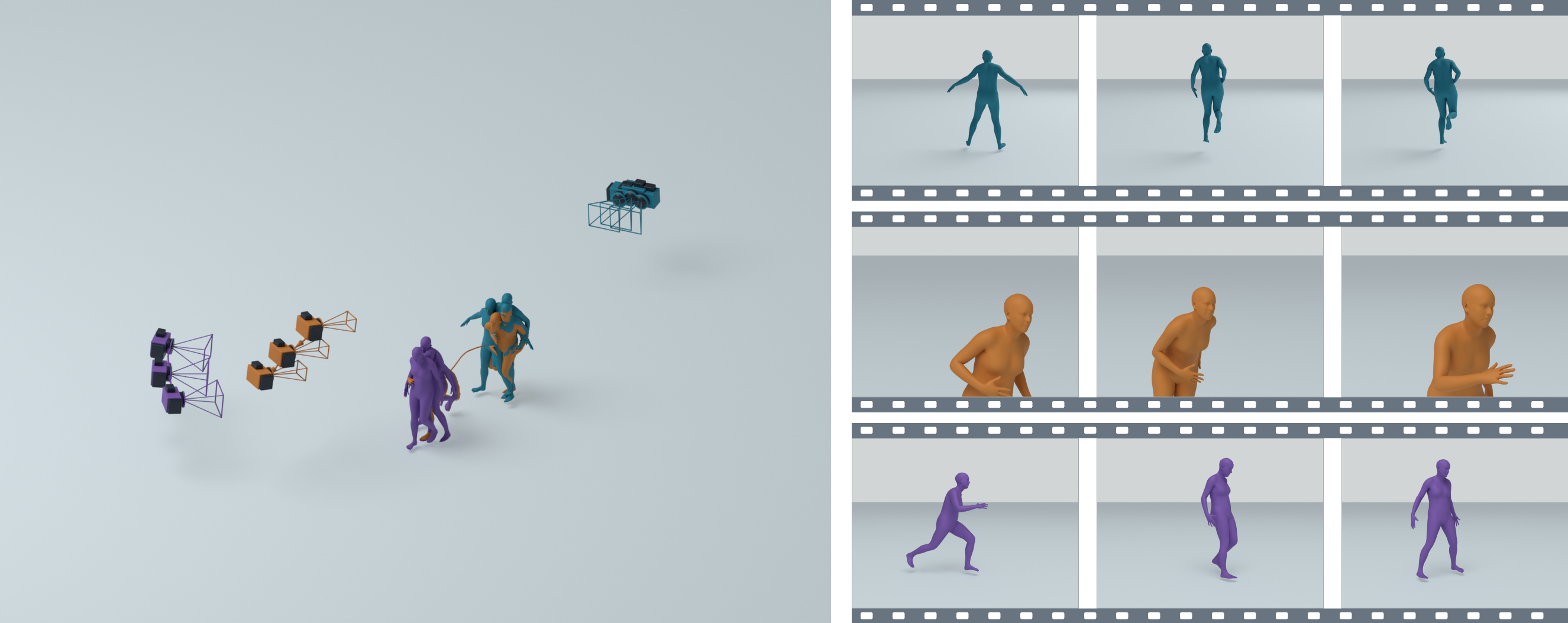}\\[0.2em]
		{\scriptsize\begin{minipage}[t][3.9\baselineskip][t]{\linewidth}\raggedright
				\pr{Motion}A man hops on one leg, jumps, and pushes forward with both hands.\\
				\pr{Camera}\textcolor{ShotA}{Full shot from the rear, moving right and back}\cut\textcolor{ShotB}{head close-up from the front-right, moving right, down, and back}\cut\textcolor{ShotC}{full shot from the front-right, moving right while panning left}.
		\end{minipage}}\\
		\centering\footnotesize (c) Three-shot generation (\ours{})
	\end{minipage}
	\caption{\textbf{Qualitative results.}
		(a)~With PulpMotion, the subject drifts and partly leaves the last frame, while \ours{} keeps it framed.
		(b,\,c)~Multi-shot results of \ours{}; colors denote shots in the renderings and prompts.}
	\label{fig:qualitative}
    \vspace{-0.3cm}
\end{figure*}

\paragraph{Joint generation.}
\ours{} outperforms PulpMotion on all metrics.
Its motion reaches an FID of 0.228 and an R@3 of 80.27 (GT: 81.45), versus 2.724 and 55.04, since our motion branch is the pre-trained \hy{} whereas PulpMotion learns both modalities from limited paired data.
For camera, FD$_\text{CLaTr}$ drops from 53.09 to 16.07; for framing, FD$_\text{Framing}$ drops by a factor of 30 (70.03 $\to$ 2.32) and the out-of-frame rate from 4.77\% to 0.05\%.
Although PulpMotion models framing as an auxiliary modality, its camera drifts more and its subject leaves the frame more often (\cref{fig:qualitative}a).

\paragraph{Multi-shot generation.}
On the multi-shot sequences (\cref{tab:main}, middle), cameras generated from the ground-truth motion stay close to the reference across cuts (CLaTr-Score 81.33 vs.\ 81.94; FD$_\text{Framing}$ 0.13).
Under joint generation, the motion stays close to the ground truth (R@3 78.42 vs.\ 79.99) and the target leaves the frame in only 0.15\% of the frames.
\Cref{fig:qualitative}b,c show the continuous motion filmed from different viewpoints and scales.

\paragraph{Motion-conditioned vs.\ joint generation.}
Joint generation yields a higher FD$_\text{CLaTr}$ than motion-conditioned generation (multi-shot: 7.06 vs.\ 3.82; full: 8.91 vs.\ 2.28), likely because a generated motion can differ from the ground truth while still matching the prompt, and the camera follows this motion rather than the recorded one.
Framing nonetheless stays accurate (Out 0.145\% and 0.069\%) and Coverage stays high (0.849 and 0.800).

\subsection{Shot Planning}
\label{sec:shot}

\begin{table}[t]
\centering
\caption{\textbf{Cut-time prediction} on the multi-shot test set.
Cuts match within $\tau = 0.5$\,s; P/R/F1 in \%; MAE (s) over matched cuts.}
\label{tab:cut}
\footnotesize
\setlength{\tabcolsep}{4pt}
\begin{tabularx}{\columnwidth}{l*{4}{Y}}
\toprule
Method & P$\uparrow$ & R$\uparrow$ & F1$\uparrow$ & MAE$\downarrow$ \\
\midrule
Equal duration     & 80.45 & 80.45 & 80.45 & \textbf{0.191} \\
Duration prior     & 84.19 & 84.19 & 84.19 & 0.222 \\
\midrule
\rowcolor{oursrow}
Planner (ours)     & \textbf{84.69} & \textbf{84.69} & \textbf{84.69} & 0.222 \\
\bottomrule
\end{tabularx}
\vspace{-0.4cm}
\end{table}

The results above use ground-truth cut times; when the script gives only the number of shots, a lightweight planner predicts them.
Predicted cuts are matched one-to-one to ground-truth cuts within $\tau = 0.5$\,s (15 frames).
We compare the planner with shots of \emph{equal duration} and with a \emph{duration prior} that places cuts by the average relative shot lengths in training; since all methods produce the prescribed number of cuts, precision and recall coincide.
As shown in \cref{tab:cut}, the planner achieves the highest F1 (84.69\%), most of whose gain over equal duration (80.45\%) is already obtained by the duration prior (84.19\%): scripted shots are typically unequal in length, and the planner adds 0.5 points by adapting cut times to each sequence.
Equal duration has the lowest MAE, but MAE covers only matched cuts.

\subsection{Ablation Study}
\label{sec:ablation}

\begin{table}[t]
\centering
\caption{\textbf{Ablation study} (joint generation, full test set).
Upper: component/sampling variants. Lower: losses added cumulatively to Base ($\mathcal{L}_\text{flow}$ and temporal differences); $\mathcal{L}_\text{ang}$: angular term of $\mathcal{L}_\text{dyn}$.
FD$_\text{C}$/FD$_\text{F}$: FD$_\text{CLaTr}$/FD$_\text{Framing}$ ($\times10^{2}$); In: close-shot in-frame \%.}
\label{tab:ablation}
\footnotesize
\setlength{\tabcolsep}{2pt}
\begin{tabularx}{\columnwidth}{lYc*{4}{Y}}
\toprule
Variant & FD$_\text{C}\!\downarrow$ & CLaTr$\uparrow$ & FD$_\text{F}\!\downarrow$ & In$\uparrow$ & AA$\downarrow$ & AJ$\downarrow$ \\
\midrule
w/o time-aligned train. & 8.63 & 79.12 & 2.71 & 97.92 & 12.19 & 226.7 \\
w/o low-pass head       & \textbf{7.23} & \textbf{79.63} & \textbf{2.16} & 98.46 & 5.88  & 201.7 \\
Two-stage sampling      & 10.12 & 79.27 & 2.26 & 98.29 & 4.17 & 58.8 \\
\midrule
Base                               & 9.42 & 79.51 & 2.41 & 96.92 & 5.50 & 97.7  \\
$+\,\mathcal{L}_\text{proj}$       & 9.26 & 79.56 & 2.32 & 98.29 & 5.81 & 111.4 \\
$+\,\mathcal{L}_\text{ray}$        & 8.92 & \textbf{79.63} & 2.27 & \textbf{98.47} & 6.08 & 123.9 \\
\midrule
\rowcolor{oursrow}
Full ($+\,\mathcal{L}_\text{ang}$) & 8.91 & 79.60 & 2.33 & 98.40 & \textbf{4.14} & \textbf{58.4}  \\
\bottomrule
\end{tabularx}
\vspace{-0.4cm}
\end{table}

\paragraph{Time-aligned training.}
In \cref{tab:ablation}, a model trained only on clean motion ($\rho{=}0$) never sees the coarse motion estimates of early denoising steps and becomes unstable at inference, with AA and AJ $2.9\times$ and $3.9\times$ those of the full model.
Framing also degrades (FD$_\text{Framing}$ $+16\%$, In 97.92\%).

\paragraph{Joint vs.\ two-stage sampling.}
A simpler alternative first samples the full motion with \hy{} and then generates the camera from it.
With the same weights and inference cost, this two-stage variant raises FD$_\text{CLaTr}$ from 8.91 to 10.12 and lowers CLaTr-Score (79.27 vs.\ 79.60), with comparable framing and smoothness (FD$_\text{Framing}$ 2.26 vs.\ 2.33; AJ 58.8 vs.\ 58.4).
Synchronized denoising thus mainly improves trajectory realism, matching training, where the camera sees coarse motion that is refined as the pose emerges.

\paragraph{Low-pass head.}
Removing the low-pass head raises AJ $3.5\times$ and AA 42\%; its lower FDs barely penalize high-frequency shake, yet jitter is the most visible artifact.

\paragraph{Loss terms.}
$\mathcal{L}_\text{proj}$ raises the close-shot in-frame rate from 96.92\% to 98.29\% and lowers both FDs, so trajectory supervision alone does not ensure correct framing; $\mathcal{L}_\text{ray}$, an orientation signal independent of visibility, further improves all framing and trajectory metrics.
Both framing terms make the camera track its target more aggressively, raising AJ (97.7 $\to$ 123.9); the angular term of $\mathcal{L}_{\text{dyn}}$ removes this extra jitter (AA $-32\%$, AJ $-53\%$) with nearly unchanged framing.

\section{Conclusion}
\label{sec:conclusion}

We presented MotionMontage, a human--camera dataset with part-level close-ups and multi-shot transitions from synthetic and reconstructed movie data, and MontageDiT, which jointly generates human motion and multi-shot camera trajectories, keeping close-up targets in frame and cutting between viewpoints while the action continues.
Multi-subject scenes and camera-aware motion are natural next steps.

\section*{LLM Usage Statement}

LLMs were used in two ways.
\emph{Research:} Qwen~\cite{qwenproject} generates action descriptions for the reconstructed movie data (\cref{sec:annotation}), and Qwen3~\cite{qwen} is the frozen text encoder of MontageDiT; all other annotations are derived from trajectory geometry by rule.
\emph{Writing:} an LLM assistant(ChatGPT) was used for proofreading and consistency checks; it generated no research ideas, experiments, or results.
The authors reviewed all LLM-assisted content and take full responsibility for the final manuscript.

{
    \small
    \bibliographystyle{ieeenat_fullname}
    \bibliography{main}
}


\end{document}